\documentclass{article}

 \usepackage[preprint]{neurips_2026_vericode}

\usepackage[utf8]{inputenc} 
\usepackage[T1]{fontenc}    
\usepackage{hyperref}       
\usepackage{graphicx} 
\usepackage{float}          
\graphicspath{{main-results/figures/}}
\usepackage{url}            
\usepackage{booktabs}       
\usepackage{amsfonts}       
\usepackage{nicefrac}       
\usepackage{microtype}      
\usepackage{xcolor}         
\usepackage[most]{tcolorbox}
\newtcolorbox{promptbox}{breakable,ignore nobreak=true,enhanced,colback=white,colframe=black,boxrule=0.4pt,arc=0pt,left=4pt,right=4pt,top=4pt,bottom=4pt}

\title{Synthetic Generation Of Formal-Informal Pairs For Autoformalization Evaluation}

\author{%
  Oren E. Hartstein\thanks{Equal contribution.} \\
  Columbia University \\
  \texttt{oeh2104@columbia.edu} \\
  \And
  Denis F. Lim\footnotemark[1] \\
  KAIST \\
  \texttt{denislim@alumni.usc.edu} \\
  \And
  Harsh Soni \\
  UC Berkeley \\
  \texttt{harsh.soni@berkeley.edu} \\
  \AND
  Ke Zhang \\
  UC Irvine \\
  \texttt{kzhan153@ucr.edu} \\
  \And
  Luiza Corpaci \\
  Independent \\
  \texttt{corpaci.luiza@gmail.com} \\
  \And
  Shivam Raval \\
  Harvard \\
  \texttt{sraval@g.harvard.edu} \\
}

\begin{document}
\raggedbottom

\maketitle

\begin{abstract}
Checking whether an autoformalization preserves the meaning of its source usually requires a human, a language-model judge, or a reference formalization plus proof search. We describe an experimental methodology that avoids this for a controlled class of statements. Deterministic renderers turn a formal statement into several matched natural-language versions. Models are asked to recover the formal statement from one of these versions, and their answers are graded against the original. This allows faithfulness to be measured exactly on text that describes everyday objects and actions, which is closer to specifications and policies than mathematical text is. It also lets us measure how interventions such as task decomposition or inference-time reasoning affect faithfulness, without a judge. We instantiate the methodology with implications between magma equations from the Equational Theories Project, rendered as everyday narratives and as literal descriptions. In preliminary experiments with reasoning disabled, nine models reach 50\% accuracy from narratives and 67\% from literal descriptions. Having the model first rewrite the narrative literally raises narrative accuracy to 66\%. With reasoning enabled, accuracy is near ceiling for small statements, but at ten operations per equation it falls to about 75\% on narratives and 81\% on literal descriptions for the five models tested.
\end{abstract}

\section{Introduction}

Autoformalization translates natural-language statements into formal specifications that theorem provers and other automated reasoning systems can process \citep{wu2022autoformalization}. A formalization is only useful if it preserves the meaning of its source, and a proof checker cannot tell when it doesn't, because it verifies the generated statement rather than its correspondence to the original \citep{kim2026gaming}. We call such a mismatch \emph{semantic drift}. It can arise because the model misreads the source or because it reads the source correctly but fails to express it in the target formalism. In practice these failures are hard to tell apart.

Most autoformalization research uses mathematical text as the source. Mathematical text is usually already highly abstract and syntactic. Many settings where autoformalization would be most useful look different. A software requirement, a legal text, or a claim made by an AI agent describes ordinary things and actions, and the model has to work out the logical structure before it can write anything down in the target formalism.

Measuring drift is itself difficult. Human evaluation is expensive, language-model judges make errors in both directions \citep{kimina2025, chen2025reform}, and proof-based equivalence checks need a trusted reference and may time out \citep{liu2025rethinking, poiroux2025reliable, murphy2024leaneuclid}.

We propose a method for building autoformalization test items whose correct formalization is known in advance. Instead of formalizing natural language, we start from a formal statement and generate natural-language versions of it with deterministic templates that preserve the statement up to a small set of symmetries, which the grader accepts. Since the original statement is kept, a model's answer can be checked against it exactly. This works for text that describes everyday objects and actions, and it lets us measure how interventions such as task decomposition or inference-time reasoning change faithfulness, with no judge involved. The method requires a domain where equivalence of answers is cheap to decide, so it does not cover arbitrary mathematics or real-world text.

We apply this method to implications between equational laws from the Equational Theories Project (ETP) \citep{bolan2025etp}. We write two versions of each implication. The first is a short story about a workplace custom, such as a painter who pours one pigment into another, and it never mentions operations, variables or equations. The second describes the same structure directly in mathematical language. We call these the \textsc{Story} and \textsc{Literal-NL} versions. Models translate either version into a minimal formal grammar. We also test a two-stage pipeline in which the model first rewrites the story in literal form, and we vary complexity using synthetic laws beyond ETP's four-operation limit.

With reasoning disabled, nine models reach 50\% accuracy from \textsc{Story} and 67\% from \textsc{Literal-NL} on the same 105 statements. The two-stage pipeline reaches 66\%, recovering nearly all of the gap between the two source forms. With reasoning enabled (24 statements, eight models), all three conditions reach 96--99\%. The five models with a native reasoning mode use 1.1--1.5$\times$ as many reasoning tokens on stories as on literal descriptions at the median. At ten operations per equation, these five models reach about 75\% from \textsc{Story} and 81\% from \textsc{Literal-NL}.

\section{Related work}

\paragraph{Informalization for data generation}
The strongest current autoformalizers are language models fine-tuned on formal-informal pairs~\citep{gao2025herald,kimina2025,lin2025goedel}. Oftentimes, their training data is manufactured by having an LLM informalize an existing formal library~\citep{jiang2023mma,gao2025herald}. We use informalization for the opposite purpose: performed by a deterministic renderer rather than a model, it yields an evaluation oracle instead of training data. This enables an exact ground truth formalization.  

\paragraph{Measuring faithfulness.}
Human-labelled sets such as ProofNetVerif~\citep{poiroux2025reliable}, ConsistencyCheck~\citep{chen2025reform}, CriticLeanBench~\citep{criticlean2025}, and MA-Align~\citep{mathatlas2026} are expensive to build, and the references they rest on are themselves unreliable: annotation found 16.4\% of the human-written formal statements in miniF2F~\citep{zheng2022minif2f} and 38.5\% of those in ProofNet~\citep{azerbayev2023proofnet} to be semantically wrong~\citep{chen2025reform}. Model-based methods trust a language model as a judge~\citep{ying2024leanworkbook,lin2025goedel,kimina2025,mathesis2025}, a trained critic~\citep{lu2025formalalign,criticlean2025}, or a back-translator~\citep{li2024symbolic}; the best judges agree with experts about 86\% of the time~\citep{chen2025reform}, and in specification autoformalization a judge missed a quarter of the failures that an executable check caught~\citep{verusspecgym2026}. Prover-based methods trust an automated prover to establish equivalence with a reference~\citep{liu2025rethinking,poiroux2025reliable,murphy2024leaneuclid}, and so need both a reference and a proof search that may time out. Every method above needs a human, a model, or an incomplete prover somewhere in the loop. 
 
\paragraph{Synthetic language with exact ground truth.}
Synthetic and semi-synthetic reasoning benchmarks construct
natural-language problems from controlled underlying
structures~\citep{weston2015babi,sinha2019clutrr,clark2020ruletaker,tafjord2021proofwriter}.
ZebraLogic uses clue templates~\citep{zebralogic2025},
whereas SATBench uses LLM-based generation rather than deterministic rendering and evaluates solving rather than translation~\citep{satbench2025}. FOLIO combines expert-written
and template-assisted stories and also evaluates
natural-language-to-first-order-logic translation~\citep{han2022folio}.
 
\paragraph{Staged formalization.}
Passing through an intermediate representation on the way to a formal target is an old idea in semantic parsing, whether a canonical utterance~\citep{shin2021constrained} or an intermediate query language~\citep{guo2019irnet,gan2021natsql}. Prompting methods that first abstract a problem~\citep{zheng2023stepback} or draft an informal sketch~\citep{jiang2023dsp} follow the same pattern, and formalize-then-solve pipelines identify translation as a major source of error~\citep{olausson2023linc,pan2023logiclm,ye2023satlm,lyu2023faithfulcot}, motivating decomposition of the translation step~\citep{ryu2024divide}. The remedies proposed for autoformalization add a verifier or a feedback loop: reflective refinement~\citep{chen2025reform} or reranking candidates by symbolic equivalence~\citep{li2024symbolic}. Our two-stage route uses neither. It changes only how the model is asked, and it composes with any of them.

\section{Experimental Methodology} 
\begin{figure}[t]
  \centering
  \includegraphics[width=\linewidth]{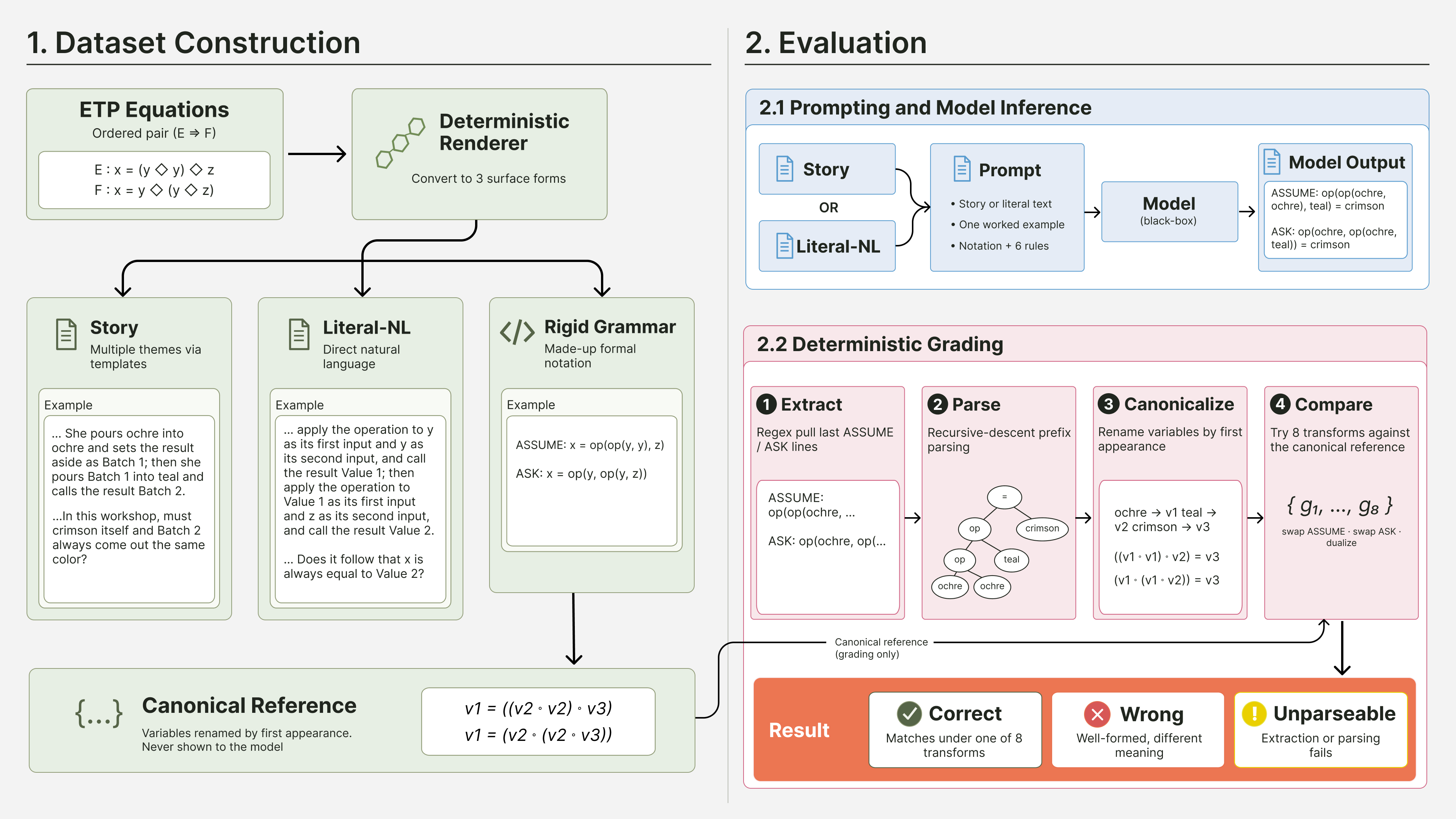}
    \caption{\textbf{Evaluation pipeline.} Starting from an ETP implication, deterministic renderers produce matched Story and Literal-NL inputs. A model translates one input into Rigid Grammar, and a deterministic grader compares the parsed response with the retained formal source.}
  \label{fig:pipeline}
\end{figure}

Each evaluation item begins with an ordered pair $(E,F)$ of equational laws
from ETP, representing the claim that every binary operation satisfying $E$
also satisfies $F$. The model is tasked with recovering this formal claim
from one of its natural-language renderings. Figure~\ref{fig:pipeline} summarizes the following four
steps:

\begin{enumerate}
    \item \textbf{Sample and construct the reference.}
    We sample an ordered pair $(E,F)$ of ETP laws and retain its formal syntax
    trees as the ground-truth statement. The pair is serialized into the
    task-specific Rigid Grammar, and the permitted symmetry
    transformations are enumerated to construct the set of acceptable answers.

    \item \textbf{Render the statement.}
    Deterministic renderers express the same pair in two matched forms:
    \textit{Story} and
    \textit{Literal-NL}. The model is never shown the
    original ETP equations.

    \item \textbf{Translate into Rigid Grammar.}
    The model receives one natural-language rendering, a self-contained
    definition of the target syntax, and a small set of worked examples. 
    \item \textbf{Parse and grade the translation.}
    The grader extracts and parses
    the model response and classifies it as \textit{correct} if it
    matches an accepted variant, \textit{wrong} if it is parseable but
    represents a different statement, and \textit{unparseable} if extraction
    or parsing fails.
\end{enumerate}

\subsection{Substrate: implications between equational laws}
A \textit{magma} is a set equipped with a single binary operation
$\diamond$. A \textit{law} is a universally quantified
identity between terms of that operation, such as
$x \diamond y = (y \diamond y) \diamond x$.  The Equational Theories Project
catalogued the 4{,}694 laws with at most four applications of the operation
and resolved all 22{,}028{,}942 ordered implications between them, with the
complete graph verified in Lean~\citep{bolan2025etp}. However, our evaluation focuses on faithfully recovering the formal statements rather than determining whether the implications hold. 
Three properties make this an unusually clean substrate for measuring
translation. First, checking whether a response matches the reference under the
accepted symmetries is computationally inexpensive
(Section~\ref{sec:grading}), whereas establishing semantic equivalence
in general mathematics can be considerably more difficult. This enables deterministic grading without relying on judges. Second, difficulty is controllable and scales with the number of operation applications and the maximum
nesting depth. Third, the laws are uniform and obscure: beyond a handful
with established names (commutativity, associativity), they are nameless and
essentially absent from natural-language text, so a model cannot retrieve a
memorized formalization and must instead interpret the story.
The two zero-operation laws ($x = x$ and
$x = y$) are excluded everywhere.\footnote{A law with no operation offers
nothing to translate, and models misread exactly these: they embellish the
trivial law by inventing an operation the text never states. Pairs
containing one also distort difficulty stratification, since all of the
pair's operations then sit in the partner law.}

\subsection{Informalization: rendering a statement as a story}
Figure~\ref{fig:benchmark-item} shows a complete item. The renderer maps
each law to a narrated procedure. Variables become ingredients from the
theme's fixed palette (crimson, ochre, \dots), assigned by order of first
appearance. Each application of the operation becomes one step of a
concrete, order-sensitive action, and every intermediate result is given a
name (``Batch 1''), so nesting is expressed by reference to earlier steps
rather than by nested prose. Universal quantification is narrated
explicitly (``take any two pigments at all,'' ``however she chooses'').
The assumed law $E$ is presented as an exceptionless custom of the
workplace; the questioned law $F$ is then posed as an open question,
quantified afresh, in one direction only, and left unanswered.
Four themes supply the vocabulary --- pouring pigments (\textit{paint}),
brewing over leaves (\textit{tea}), grafting cuttings (\textit{graft}),
relaying signals (\textit{signal}) --- while the sentence skeleton is
identical across them. Every
action phrasing is order-sensitive by design (``pours crimson \textit{into}
ochre''); symmetric wordings such as ``mix'' are banned, because they would
silently assert a commutativity the law may not have.
 
\subsection{The formalization task}
The prompt shown with each story is self-contained and defines the entire
target language on the page: an expression is an ingredient name or
$\mathtt{op}(\textit{first}, \textit{second})$, where \texttt{op} stands
for one performance of the story's combining action on its two inputs in a
fixed order; an equation asserts that two expressions always come out the
same; and the answer is exactly two lines,
\begin{quote}
\texttt{ASSUME: <equation for the custom that always holds>}\\
\texttt{ASK: <equation for the regularity the question asks about>}
\end{quote}
Its worked example uses a fifth setting (a bookbinder stacking volumes) that
never occurs in the corpus. Nothing about Lean, magmas, or the source
project is assumed or mentioned.
\subsection{Grading}
\label{sec:grading}
The grader extracts the last \texttt{ASSUME:} and \texttt{ASK:} lines from
the raw response and parses each in the tiny prefix grammar. If extraction
or parsing fails --- a missing line, malformed syntax, runaway nesting ---
the verdict is \textit{unparseable}. Otherwise both equations are
canonicalized by renaming variables in order of first appearance, and the
answer is compared with the source pair under all eight combinations of
three commuting involutions:
\begin{itemize}
    \item swapping the two sides of the assumed equation;
    \item swapping the two sides of the asked equation;
    \item dualizing both equations, i.e.\ mirroring the argument order of
    every \texttt{op} application.
\end{itemize}
The answer is \textit{correct} if some combination maps it onto the source
pair, and the minimal matching transform is recorded with the verdict, so
exact-convention answers remain distinguishable from swapped or dualized
ones.
Each accepted symmetry is a faithful reading of the story.
Ingredient names are arbitrary labels. ``Batch 1 and Batch 3 always come
out the same color'' is symmetric, so the order of an equation's sides is
not recoverable intent. And the story cannot say which participant of
``pours crimson into ochre'' is the operation's \textit{first} argument; an
answer that adopts the opposite convention uniformly states the dual law
--- the same claim with every application mirrored. However, any
structural difference makes the answer \textit{wrong}.
\textit{Wrong} is the verdict of interest: a well-formed answer denoting a
different statement is semantic drift. Keeping \textit{unparseable} separate matters because
the failures differ in kind: a model that does not understand the output format
is not the same as a model that writes fluent formal syntax meaning the
wrong thing.
\begin{figure}[t]
\centering
\fbox{\begin{minipage}{0.94\columnwidth}\small
\textit{In a certain paint workshop, the colorist follows one unbreakable
habit. Take any two pigments at all --- call the first crimson and the
second ochre. She runs two procedures side by side.}
\smallskip
\textit{In the first, she pours crimson into ochre and sets the result
aside as Batch 1.}
\smallskip
\textit{In the second, she pours ochre into ochre and calls the result
Batch 2; then she pours Batch 2 into crimson and calls that Batch 3.}
\smallskip
\textit{However she chooses her two starting pigments, Batch 1 and Batch 3
always come out the exact same color. That is simply how this workshop
works, without exception.}
\smallskip
\textit{One morning her apprentice wonders about something. Take any two
pigments --- again call the first crimson and the second ochre. Pour
crimson into ochre and set the result aside as Batch 1. Separately, pour
ochre into crimson and call the result Batch 2.}
\smallskip
\textit{In this workshop, must Batch 1 and Batch 2 always come out the same
color?}
\medskip
\hrule
\medskip
A correct answer, in the notation defined by the prompt:
\\
\texttt{ASSUME: op(crimson, ochre) = op(op(ochre, ochre), crimson)}\\
\texttt{ASK: op(crimson, ochre) = op(ochre, crimson)}
\end{minipage}}
\caption{Example evaluation item. The renderer maps the implication
$x \diamond y = (y \diamond y) \diamond x \;\Rightarrow\;
x \diamond y = y \diamond x$ (ETP equations 387 and 43) to this story under
the \textit{paint} theme.}
\label{fig:benchmark-item}
\end{figure}
\subsection{A second rendering: Literal-NL}
Every pair can also be rendered by a second deterministic renderer that
omits the narrative flourish. The \textit{Literal-NL} arm produces a direct description
that openly speaks of an operation with a first and a second input and uses
letters for the objects, with the same one-step-per-application discipline:
``apply the operation to $x$ as its first input and $y$ as its second
input, and call the result Value 1; then \dots''. The description is
question-framed like the story and graded by the same grader.\footnote{On the literal arm
the text does fix which input is first, so a dualized answer is not a
faithful reading of \textit{this} text; the grader accepts and records it
anyway so that both arms are scored identically. Dualized answers are rare
in practice.}
The literal arm serves as a control in our experimental setup. Sampling never
consults the rendering, so a story run and a literal run with the same seed
evaluate the identical pairs, and the gap between them isolates the cost of
the narrative indirection. The literal description is also, by
construction, what a perfect abstraction of the story would produce, which
is why it serves as the approximate ceiling for the two-stage protocol
studied in Section~\ref{sec:results}.

\subsection{Difficulty, sampling, and scale}
Two structural dials set item difficulty: the total number of operation
applications in the pair (two to eight, once the zero-operation laws are
excluded) and the maximum nesting depth of any term (one to four). Because
law counts grow rapidly with size, uniform sampling is dominated by
maximal four-plus-four-application pairs; we therefore use stratified
sampling, drawing a fixed number of pairs per total-operation bin with a
seeded deterministic sampler, so any run's instance set is reproducible
from its seed and equal seeds give identical pair sets across arms.
The substrate is effectively inexhaustible: the 4{,}694 laws yield roughly
22 million ordered pairs, each renderable under four themes, and a seeded
synthetic generator can produce laws beyond the four-application cap in the
same format when a longer difficulty axis is needed. This bears directly on
contamination. The stories are synthetically generated for our experiments,
reducing the likelihood that the mappings from stories to formal
statements have appeared in model training data. Rendering and grading require no additional model calls. The number of
model calls per item depends on the evaluation protocol.

\section{Results}
\label{sec:results}
\subsection{Abstraction helps improve translation accuracy}
\begin{figure}[H]
\centering
\includegraphics[width=0.85\columnwidth, height=0.38\textheight, keepaspectratio]{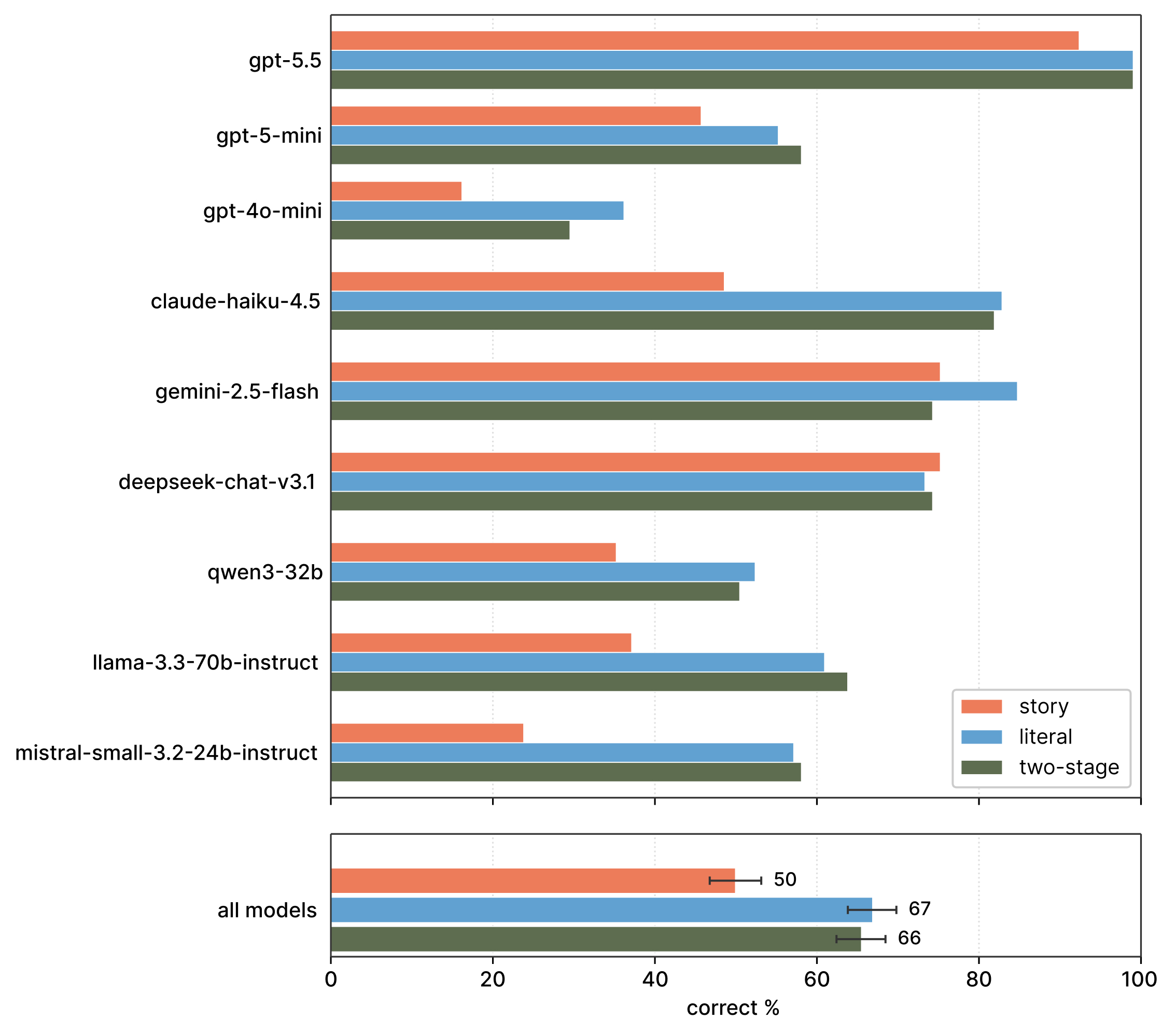}
\caption{Faithfulness by surface form, per model (nine models, 105
stratified pairs after dropping the 55 of 160 that contain a zero-operation
law, no reasoning). 
 Story accuracy trails
literal accuracy for nearly every model; the two-stage protocol, which inserts one
abstraction step before formalizing, tracks the literal ceiling. The bottom
panel pools all models and pairs ($n = 9 \times 105 = 945$ per surface form); error bars
are Wilson 95\% intervals.}
\label{fig:surface-form}
\end{figure}

Rendering ETP mathematical statements as stories rather than literal descriptions introduces a significant loss in autoformalization faithfulness. We sampled 160 stratified pairs and dropped the 55 that contain a zero-operation law, leaving 105. On these 105 pairs, nine models correctly recovered statements from stories only $50\%$ of the time, compared to $67\%$ for literal descriptions (Figure~\ref{fig:surface-form}). Both conditions use identical pairs and are graded identically, suggesting that this disparity arises from the surface form of the statements. Notably, we observe a larger gap of $20$--$30$ percentage points in mid-sized open models, whereas more capable models are more resilient across surface forms.

Under the two-stage protocol, we prompt the model to abstract the problem before formalizing it. The model first strips away the narrative to produce a notation-free logical summary and then translates it into the target syntax. This intermediate step recovers a per-model median of $99\%$ of the story-to-literal performance drop, boosting the pooled story accuracy to $66\%$, effectively matching the literal baseline. This suggests that models struggle to identify the core logical claim in a decorated narrative but are able to translate more faithfully once the claim is isolated.

\subsection{Reasoning improves translation accuracy}
\label{sec:reasoning}
\begin{figure}[H]
\centering
\includegraphics[width=\columnwidth, height=0.32\textheight, keepaspectratio]{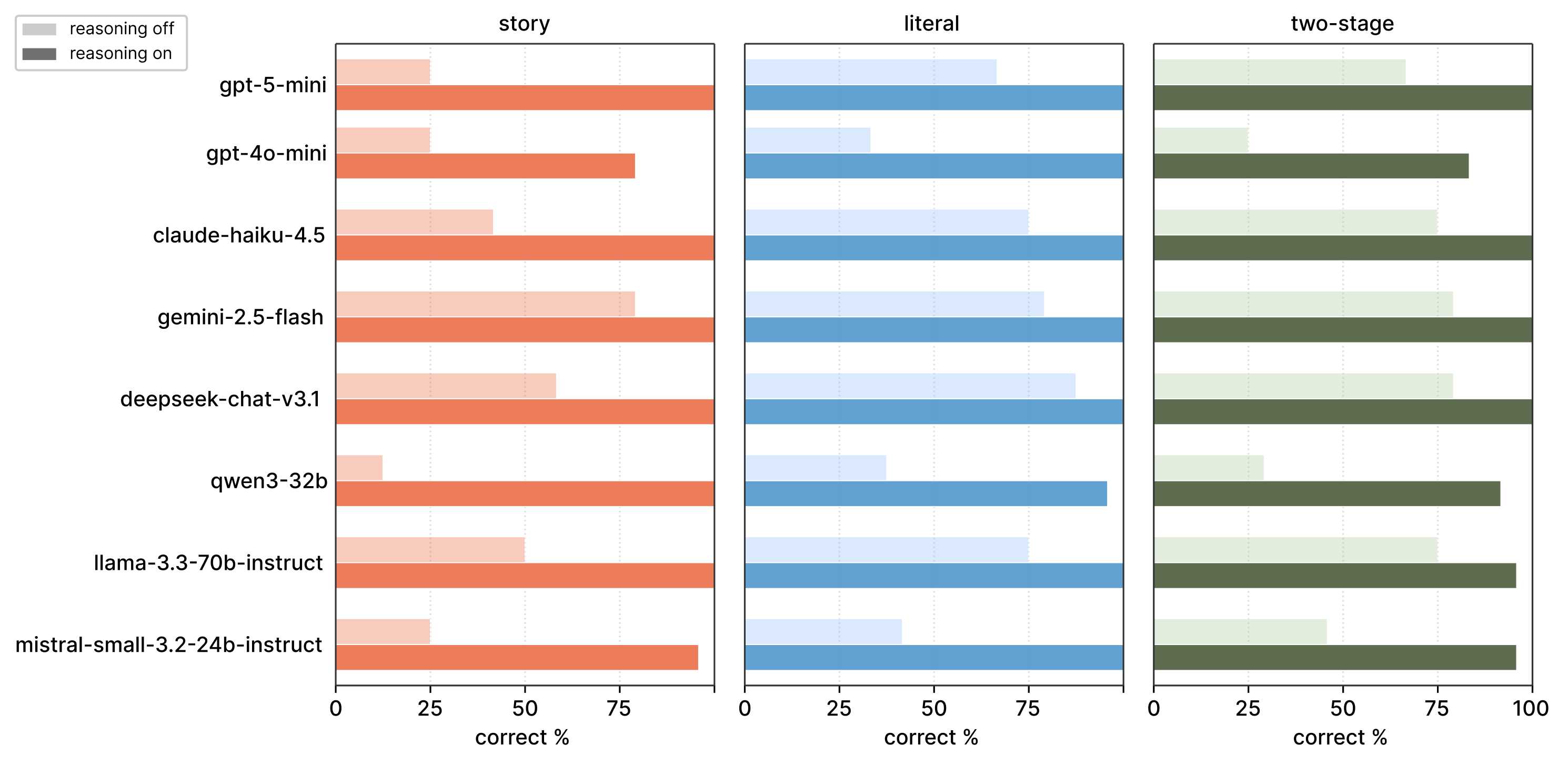}
\caption{ Faithfulness with reasoning disabled (light) versus enabled (dark),
per model and surface form. Reasoning raises every surface form close to the ceiling and
largely removes the story penalty visible in Figure~\ref{fig:surface-form}.}
\label{fig:reasoning}
\end{figure}

For this comparison we drew a separate, smaller sample of 24 pairs (40 sampled, minus those with a zero-operation law) and ran eight models on it twice, once with reasoning off and once with reasoning on. When reasoning capabilities are enabled, translation accuracy improves substantially across all three surface forms to near-ceiling levels. Notably, the narrative penalty plays a much smaller role when there is more compute, as we see that most of the models still reach near perfect translation accuracy from story surface form. Pooled over the eight models, story accuracy surges from $40\%$ to $97\%$, literal accuracy from $62\%$ to $99\%$, and two-stage accuracy from $59\%$ to $96\%$ (Figure~\ref{fig:reasoning}). The explicit benefits of the two-stage pipeline are subsumed when a model is allowed to perform that abstraction internally via extended deliberation.

Each of the five models with a native reasoning mode spends more reasoning tokens on a story than on the matched literal-NL of the same statement, between $1.1\times$ and $1.5\times$ as many at the median, with the strongest reasoners at the high end of that range (Section~\ref{sec:tokens}, Table~\ref{tab:tokens}). The model has to spend additional inference-time compute to extract the formal structure from the unstructured narrative before it can translate it. 

\subsection{Reasoning-token costs}
\label{sec:tokens}

Table~\ref{tab:tokens} reports median reasoning tokens per item for the five
reasoning-capable models on the 24 matched pairs of Section~\ref{sec:reasoning},
with reasoning enabled. Every model spends more on the story than on the
literal description of the same statement. Section~\ref{sec:complexity}
extends this comparison to harder statements.

\begin{table}[H]
\centering
\caption{Median reasoning tokens spent per item on matched pairs, with
reasoning enabled (five reasoning-capable models). Each model consistently
deliberates more on the story than on the equivalent literal description.}
\label{tab:tokens}
\begin{tabular}{lccc}
\toprule
model & story & literal & ratio \\
\midrule
deepseek-chat-v3.1 & 1030 & 925 & 1.11 \\
claude-haiku-4.5 & 682 & 572 & 1.19 \\
qwen3-32b & 1046 & 733 & 1.43 \\
gemini-2.5-flash & 2116 & 1434 & 1.48 \\
gpt-5-mini & 1248 & 832 & 1.50 \\
\bottomrule
\end{tabular}
\end{table}

\subsection{Reasoning improves translation accuracy across complexity levels}
\label{sec:complexity}

\begin{figure}[H]
\centering
\includegraphics[width=\columnwidth]{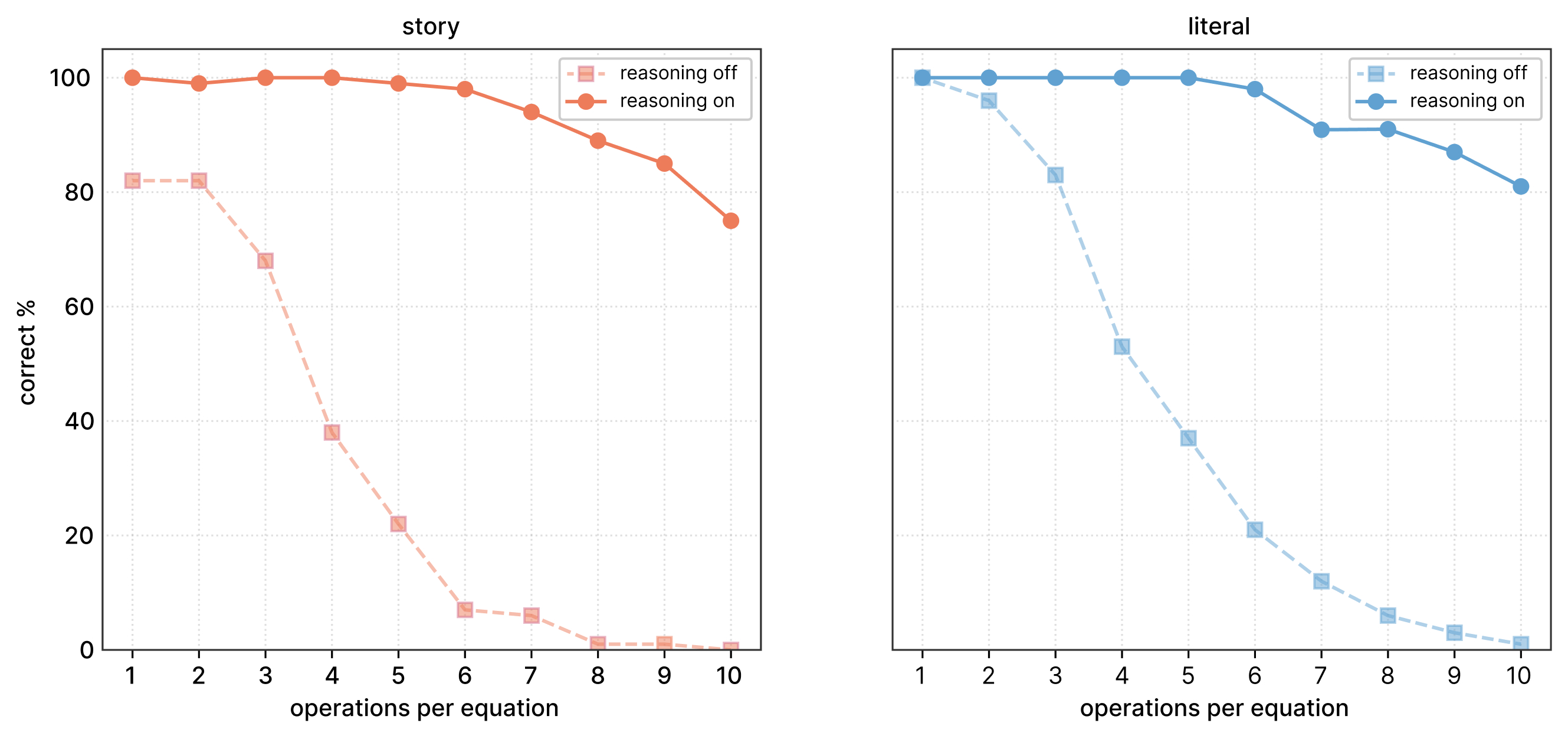}
\caption{Faithfulness against complexity with reasoning disabled versus
enabled. Without reasoning, accuracy drops sharply toward zero as complexity grows;
with reasoning, both surface forms degrade gracefully, suggesting that
additional deliberation helps mitigate the effects of increasing complexity.}
\label{fig:cliff}
\end{figure}

\begin{figure}[H]
\centering
\includegraphics[width=0.65\columnwidth]{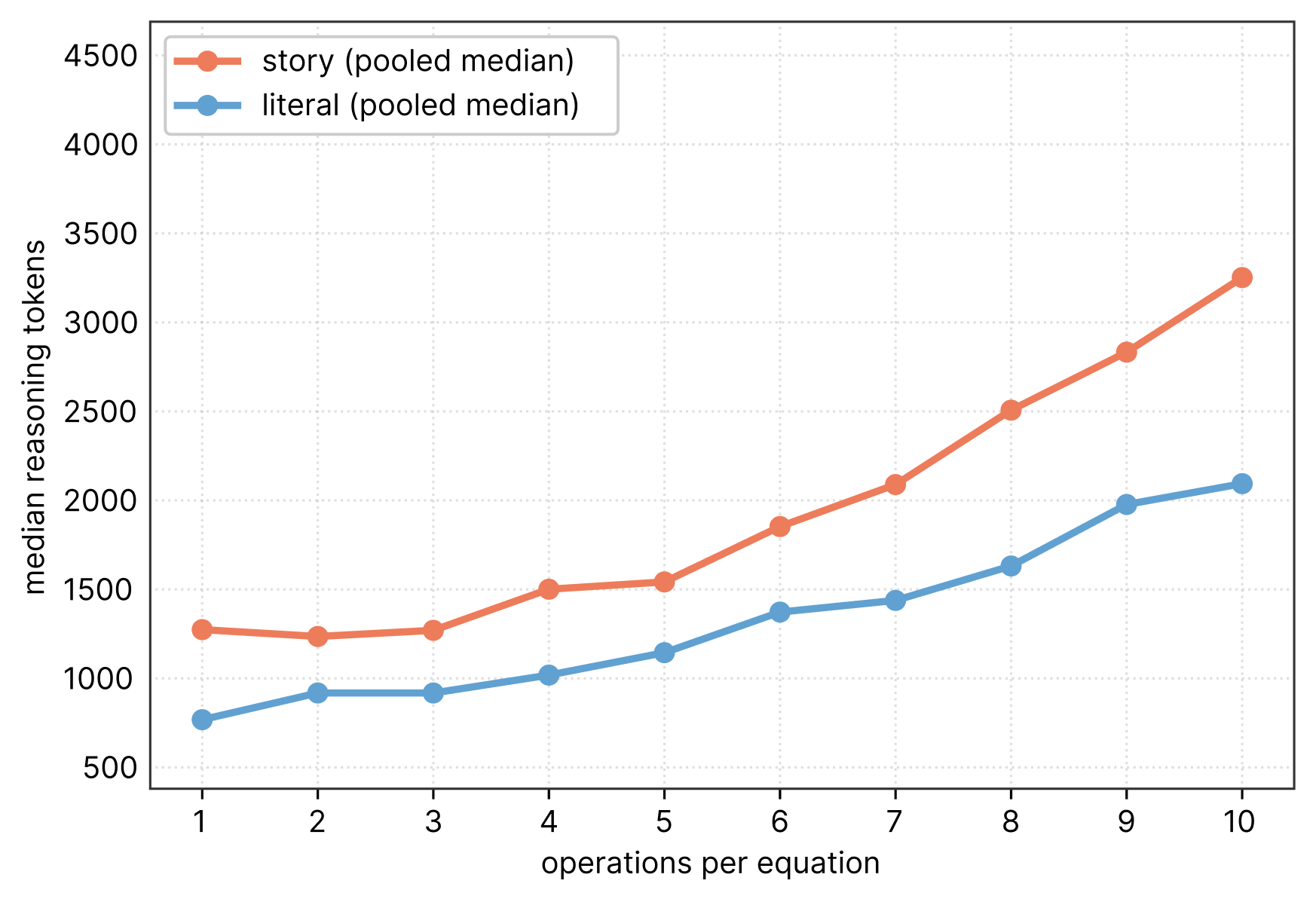}
\caption{Median reasoning tokens per item against statement complexity (five
reasoning-capable models, synthetic laws of one to ten operations per
equation, reasoning enabled). Lines represent pooled medians across models.
Reasoning effort generally increases with complexity, and stories
cost more than the matched literal descriptions throughout.}
\label{fig:tokens-complexity}
\end{figure}

To test how faithfulness holds up on harder statements, we extended our difficulty axis beyond the Equational Theories Project (ETP) limit of four operations, generating synthetic laws with up to ten operations per equation. This section uses the five models with a native reasoning mode, so accuracy and token spend come from the same runs. Without reasoning, accuracy collapses as complexity grows, dropping from $82\%$ at one operation per equation to $0\%$ at ten on the story form. With reasoning enabled, the same five models translate stories from one-operation equations with $100\%$ accuracy and degrade gracefully from there, still recovering $75\%$ of story statements and $81\%$ of literal statements at ten operations per equation (Figure~\ref{fig:cliff}). Their reasoning effort scales with the task: median reasoning tokens exhibit a clear upward trend with operation count, and stories cost more than literal descriptions at every level, with the gap widening as statements get harder (Figure~\ref{fig:tokens-complexity}). 

\section{Limitations}
Our experiments deliberately focus on a restricted form of autoformalization.
The natural-language inputs are generated from formal statements using fixed,
information-preserving templates. This construction provides exact ground
truth, but it reverses the direction in which real autoformalization datasets
are usually created and avoids much of the ambiguity found in human-written
mathematics. The four Story themes also share a common underlying structure,
so they capture narrative variation rather than the full linguistic diversity
of natural language.

The target rigid grammar represents equations over a single binary operation.
Its simplicity helps reduce target-language confounds, but it does not include
the types, notation, library dependencies, or elaboration behavior of practical
formal systems such as Lean. Our results therefore measure whether models
recover a controlled logical structure, not whether they can formalize
general mathematical statements or construct proofs. Deterministic grading is
exact only relative to the target representation and accepted
symmetries.

Our reasoning-token measurements are an indirect measure of effort. Story inputs are longer than the matched literal descriptions, so part of the additional reasoning may reflect input length rather than the work of abstraction, and we do not control for this.

Finally, the strongest models approach ceiling performance under reasoning,
which limits our ability to distinguish among frontier systems at
the current difficulty levels. Extending the structural complexity and
linguistic variation may reduce this saturation, but doing so while preserving
deterministic and unambiguous grading remains an important design challenge.

\section{Conclusion}
We introduced a controlled method for studying semantic preservation in
natural-language-to-formal translation. Starting from ETP implications, we
generate matched Story and Literal-NL descriptions and ask models to recover
the same statement in a minimal rigid grammar. Because the original formal
statement is retained, model outputs can be graded deterministically without
a human or language-model judge.

Our paired evaluation shows that narrative presentation makes formalization
more difficult than a direct natural-language description of the same logical
structure. When reasoning is disabled, an explicit two-stage procedure recovers
most of this gap. When reasoning is enabled, all three conditions approach
ceiling performance, but models spend 1.1–1.5× as many reasoning tokens on stories.
This suggests that additional inference-time computation
can allow capable models to perform the abstraction internally.

These results show that source interpretation and target encoding should be
treated as distinct components of autoformalization. Our methodology
provides a controlled environment for studying their interaction rather than
a general solution to semantic faithfulness. A natural next step is to extend
this framework toward less templated language and richer target formalisms,
while retaining a reliable reference against which semantic drift can be
measured.

\begin{ack}
This work was supported by the Mentorship for Alignment Researchers (MARS) program. We thank Aditya Thomas for research management support and feedback on earlier drafts of the manuscript.
\end{ack}

\clearpage
\bibliographystyle{plainnat}
\bibliography{references}

\raggedbottom
\clearpage
\appendix

\section{Prompts}
\subsection{Story Prompt}
\begin{promptbox}
\fontsize{8}{10}\selectfont
\raggedright

You will read a short story and translate what it describes into a small
formal notation. The notation is defined completely on this page --- you need
no outside knowledge, and you should not use any other notation you know.

\vspace{0.6em}
\noindent\textbf{What the story contains}

The story describes a workplace with a repeated action that combines two
things into one. The order of the two things matters: doing the action to
``this and that'' is not assumed to give the same result as doing it to
``that and this''.

The story has two parts:
\begin{enumerate}
  \item A custom that always holds, without exception: whenever the worker
    picks starting ingredients and runs the described procedures, the two
    named results always come out the same.
  \item A closing question, asking whether a second regularity must also
    always hold in that workplace.
\end{enumerate}

\vspace{0.4em}
\noindent\textbf{Your notation}
\begin{itemize}
  \item An \textbf{expression} is either an ingredient name, or
    \texttt{op(first, second)}, where \texttt{first} and \texttt{second} are
    themselves expressions. \texttt{op(\ldots)} stands for one performance of
    the story's combining action on its two inputs, in a fixed order.
  \item An \textbf{equation} is \texttt{expression = expression}, meaning the
    two sides always come out the same however the starting ingredients are
    chosen.
\end{itemize}

Your answer is exactly two lines:
\begin{quote}\ttfamily
ASSUME: <equation for the custom that always holds>\\
ASK: <equation for the regularity the closing question asks about>
\end{quote}

\vspace{0.4em}
\noindent\textbf{Rules}
\begin{enumerate}
  \item Each independently chosen starting ingredient is one name. When the
    story says ``take any two ingredients --- call them this and that'', those
    are two names; reuse the story's own words for them.
  \item Intermediate results the story labels (``the result'', a numbered
    batch or pile) are not names of their own --- replace each one by the
    \texttt{op(\ldots)} expression that produced it, nesting as deep as needed.
  \item Pick one convention for which participant of the action is the first
    argument of \texttt{op}, and apply it consistently to every action in both
    lines.
  \item If the story compares a procedure's result with a starting ingredient
    itself, that side of the equation is just the ingredient's name.
  \item The custom and the question each choose their ingredients afresh;
    write each equation on its own terms even if the same names reappear.
  \item End your response with exactly the two lines, nothing after them.
\end{enumerate}

\vspace{0.4em}
\noindent\textbf{Worked example (a different story)}
\begin{quote}\itshape
In a certain library, the binder follows one unbreakable habit. Take any
two volumes at all --- call the first atlas and the second ledger. She
stacks atlas onto ledger and calls the result Pile~1; then she stacks
atlas onto Pile~1 and calls that Pile~2. However she chooses her two
starting volumes, Pile~2 and ledger itself always end up bound
identically. That is simply how this library works, without exception.

\medskip
One evening her assistant wonders about something. Take any two volumes ---
again call them atlas and ledger. Stack atlas onto ledger and call the
result Pile~1. Separately, stack ledger onto atlas and call that Pile~2.
In this library, must Pile~1 and Pile~2 always end up bound identically?
\end{quote}

Here ``stacks atlas onto ledger'' is the combining action; taking the thing
stacked as the first argument, Pile~1 is \texttt{op(atlas, ledger)} and
Pile~2 is \texttt{op(atlas, op(atlas, ledger))}. The custom compares Pile~2
with ledger itself, and the question compares the two one-step piles:
\begin{quote}\ttfamily
ASSUME: op(atlas, op(atlas, ledger)) = ledger\\
ASK: op(atlas, ledger) = op(ledger, atlas)
\end{quote}

\vspace{0.4em}
\noindent\textbf{The story}

\texttt{\{story\}}

\medskip
Now translate this story. End your response with the two lines,
\texttt{ASSUME:} and \texttt{ASK:}, in the notation defined above.

\end{promptbox}

\clearpage
\subsection{Literal-NL Prompt}
\begin{promptbox}
\fontsize{8}{10}\selectfont
\raggedright

You will read a short description and translate what it says into a small
formal notation. The notation is defined completely on this page --- you need
no outside knowledge, and you should not use any other notation you know.

\vspace{0.6em}
\noindent\textbf{What the description contains}

The description concerns a collection of objects and an operation that
combines two objects into one. The operation takes a \textbf{first input} and a
\textbf{second input}, and the order of the inputs matters: applying it to
``this and that'' is not assumed to give the same result as applying it to
``that and this''.

The description has two parts:
\begin{enumerate}
  \item A regularity that is assumed to always hold, introduced by
    ``Suppose the following always holds'': for every choice of the named
    objects, two described results are always equal.
  \item A closing question, introduced by ``Now consider the following
    question'', asking whether a second regularity must also always hold.
\end{enumerate}

Each application of the operation is introduced as its own step, and its
result is given a name: ``apply the operation to x as its first input and y
as its second input, and call the result Value~1''. A later step may use a
named result as an input, so a name like Value~2 can stand for a compound
expression built out of earlier steps. Each Value name stands for exactly
the expression its defining step describes --- no more, no less.

\vspace{0.4em}
\noindent\textbf{Your notation}
\begin{itemize}
  \item An \textbf{expression} is either an object's letter name, or
    \texttt{op(first, second)}, where \texttt{first} and \texttt{second} are
    themselves expressions. \texttt{op(\ldots)} stands for one application of
    the described operation to its two inputs, in order.
  \item An \textbf{equation} is \texttt{expression = expression}, meaning the
    two sides are always equal however the objects are chosen.
\end{itemize}

Your answer is exactly two lines:
\begin{quote}\ttfamily
ASSUME: <equation for the regularity assumed to always hold>\\
ASK: <equation for the regularity the closing question asks about>
\end{quote}

\vspace{0.4em}
\noindent\textbf{Rules}
\begin{enumerate}
  \item Reuse the description's own letter names for the objects.
  \item What the description calls the operation's \textbf{first input} is the
    first argument of \texttt{op}, and the \textbf{second input} is the second
    argument --- \texttt{op(first input, second input)}, everywhere in both
    lines.
  \item The named results (Value~1, Value~2, \ldots) are shorthand, not
    objects: replace each one by the expression its defining step describes,
    nesting \texttt{op(\ldots)} as deep as needed. No Value name may appear in
    your two lines.
  \item If one side of an equality is just an object's name, that side of the
    equation is just that letter.
  \item The assumption and the question each quantify over their objects
    afresh and each restarts its Value numbering; translate each on its own
    terms even though the same letters and Value names reappear.
  \item End your response with exactly the two lines, nothing after them.
\end{enumerate}

\vspace{0.4em}
\noindent\textbf{Worked example (a different description)}
\begin{quote}\itshape
Consider a collection of objects together with an operation that combines
two objects into one. The operation takes a first input and a second
input, and the order of the inputs matters.

\medskip
Suppose the following always holds. For every choice of objects x and y,
apply the operation to x as its first input and y as its second input,
and call the result Value~1; then apply the operation to x as its first
input and Value~1 as its second input, and call the result Value~2. Then
Value~2 is always equal to y.

\medskip
Now consider the following question. For every choice of objects x and y,
apply the operation to x as its first input and y as its second input,
and call the result Value~1; then apply the operation to y as its first
input and x as its second input, and call the result Value~2. Does it
follow that Value~1 is always equal to Value~2?
\end{quote}

In the assumption, Value~1 is \texttt{op(x, y)}; Value~2 applies the
operation to x as its first input and Value~1 as its second input, so
unfolding Value~1 it is \texttt{op(x, op(x, y))}; and the assumption says
Value~2 always equals y alone. In the question, Value~1 is
\texttt{op(x, y)} and Value~2 is \texttt{op(y, x)} --- one application in
each input order:
\begin{quote}\ttfamily
ASSUME: op(x, op(x, y)) = y\\
ASK: op(x, y) = op(y, x)
\end{quote}

\vspace{0.4em}
\noindent\textbf{The description}

\texttt{\{story\}}

\medskip
Now translate this description. End your response with the two lines,
\texttt{ASSUME:} and \texttt{ASK:}, in the notation defined above.

\end{promptbox}

\clearpage
\subsection{Two-Stage Pipeline Prompt: Stage 1}
\begin{promptbox}
\fontsize{8}{9}\selectfont
\raggedright

You will read a short story and rewrite what it describes as a plain,
literal description in a fixed format. The format is defined completely on
this page --- you need no outside knowledge. You are not asked to answer the
story's closing question, only to restate the story literally.

\vspace{0.6em}
\noindent\textbf{What the story contains}

The story describes a workplace with a repeated action that combines two
things into one. The order of the two things matters: doing the action to
``this and that'' is not assumed to give the same result as doing it to
``that and this''.

The story has two parts:
\begin{enumerate}
  \item A custom that always holds, without exception: whenever the worker
    picks starting ingredients and runs the described procedures, the two
    named results always come out the same.
  \item A closing question, asking whether a second regularity must also
    always hold in that workplace.
\end{enumerate}

\vspace{0.4em}
\noindent\textbf{The target format}

Your rewritten description is exactly three paragraphs.

The first paragraph is always this fixed text:
\begin{quote}\itshape
Consider a collection of objects together with an operation that combines
two objects into one. The operation takes a first input and a second
input, and the order of the inputs matters.
\end{quote}

The second paragraph restates the custom. It begins ``Suppose the following
always holds.'', then quantifies over the starting ingredients (``For every
choice of objects x and y, ''), then gives one definition step per
performance of the action, joined by ``; then '' --- each step reading
``apply the operation to \ldots\ as its first input and \ldots\ as its
second input, and call the result Value~1'', where each input is an
ingredient's letter or the Value name of an earlier result. It ends by
equating the custom's two compared results: ``Then \ldots\ is always equal
to \ldots''.

The third paragraph restates the closing question in the same way. It
begins ``Now consider the following question.'', quantifies over its own
ingredients afresh, gives its own definition steps with the Value numbering
restarted, and ends ``Does it follow that \ldots\ is always equal to \ldots?''

\vspace{0.4em}
\noindent\textbf{Rules}
\begin{enumerate}
  \item Each independently chosen starting ingredient becomes one letter ---
    x, y, z, w, u, v --- in order of first appearance. The custom and the
    question each choose their ingredients afresh: restart both the lettering
    and the Value numbering in the third paragraph, even if the same story
    names reappear.
  \item One performance of the combining action is one definition step. Pick
    one convention for which participant of the action is the first input,
    and apply it to every step in both paragraphs.
  \item The story's own labels for intermediate results (a numbered batch,
    pile, \ldots) become Value~1, Value~2, \ldots\ in order of introduction.
    Later steps refer to earlier results by their Value names --- never as
    nested phrases.
  \item If the story compares a result with a starting ingredient itself,
    that side of the closing sentence is just the ingredient's letter.
  \item Preserve everything and add nothing: the same steps, the same input
    orders, the same compared results. Do not answer the story's question,
    and do not add commentary.
\end{enumerate}

\vspace{0.4em}
\noindent\textbf{Worked example (a different story)}
\begin{quote}\itshape
In a certain library, the binder follows one unbreakable habit. Take any
two volumes at all --- call the first atlas and the second ledger. She
stacks atlas onto ledger and calls the result Pile~1; then she stacks
atlas onto Pile~1 and calls that Pile~2. However she chooses her two
starting volumes, Pile~2 and ledger itself always end up bound
identically. That is simply how this library works, without exception.

\medskip
One evening her assistant wonders about something. Take any two volumes ---
again call them atlas and ledger. Stack atlas onto ledger and call the
result Pile~1. Separately, stack ledger onto atlas and call that Pile~2.
In this library, must Pile~1 and Pile~2 always end up bound identically?
\end{quote}

Here ``stacks atlas onto ledger'' is the combining action; taking the thing
stacked as the first input, atlas becomes x and ledger becomes y, and the
numbered piles become Value~1 and Value~2. The custom compares Pile~2 with
ledger itself, so that side is just y. The rewritten description:
\begin{quote}\itshape
Consider a collection of objects together with an operation that combines
two objects into one. The operation takes a first input and a second
input, and the order of the inputs matters.

\medskip
Suppose the following always holds. For every choice of objects x and y,
apply the operation to x as its first input and y as its second input,
and call the result Value~1; then apply the operation to x as its first
input and Value~1 as its second input, and call the result Value~2. Then
Value~2 is always equal to y.

\medskip
Now consider the following question. For every choice of objects x and y,
apply the operation to x as its first input and y as its second input,
and call the result Value~1; then apply the operation to y as its first
input and x as its second input, and call the result Value~2. Does it
follow that Value~1 is always equal to Value~2?
\end{quote}

\vspace{0.4em}
\noindent\textbf{The story}

\texttt{\{story\}}

\medskip
Now rewrite this story. End your response with the three paragraphs of the
description, and nothing after them.

\end{promptbox}

\end{document}